\documentclass[letterpaper]{article} 
\usepackage{aaai2027}  
\usepackage[hyphens]{url}  
\usepackage{graphicx} 
\usepackage{natbib}  
\usepackage{caption} 
\usepackage{algorithm}
\usepackage{algorithmic}
\usepackage{newfloat}
\usepackage{listings}
\DeclareCaptionStyle{ruled}{labelfont=normalfont,labelsep=colon,strut=off} 
\floatstyle{ruled}
\newfloat{listing}{tb}{lst}{}
\floatname{listing}{Listing}
\usepackage{booktabs}
\usepackage{amsfonts}
\usepackage{amssymb}
\usepackage{amsmath}
\newcommand{\mathbbm}[1]{\mathbb{#1}}
\usepackage{colortbl}
\usepackage{hhline}
\usepackage{tabularx}
\usepackage{multirow}
\definecolor{tablehead}{RGB}{235,235,235}
\definecolor{bestrow}{RGB}{232,242,232}
\definecolor{hiderow}{RGB}{239,239,239}
\newcommand{\tighttoprule}{\specialrule{\heavyrulewidth}{0pt}{0pt}}
\newcommand{\tightmidrule}{\specialrule{\lightrulewidth}{0pt}{0pt}}
\newcommand{\tightbottomrule}{\specialrule{\heavyrulewidth}{0pt}{0pt}}
\newcolumntype{Y}{>{\centering\arraybackslash}X}
\newcolumntype{Z}{%
>{\columncolor{white}[\tabcolsep][0pt]\centering\arraybackslash}X%
}
\newcolumntype{Q}[1]{>{\hsize=#1\hsize\linewidth=\hsize\centering\arraybackslash}X}
\newcommand{\fourvals}[4]{#1\hspace{0.18em}/\hspace{0.18em}#2\hspace{0.18em}/\hspace{0.18em}#3\hspace{0.18em}/\hspace{0.18em}#4}
\newcommand{\tightpair}[2]{#1\kern-0.12em/\kern-0.12em#2}
\newcommand{\objectlegend}{%
\begin{tabular}{@{}>{\centering\arraybackslash}m{0.0488\textwidth}@{\hspace{0.40em}}>{\raggedright\arraybackslash}m{0.082\textwidth}@{}}
\includegraphics[width=0.0475\textwidth]{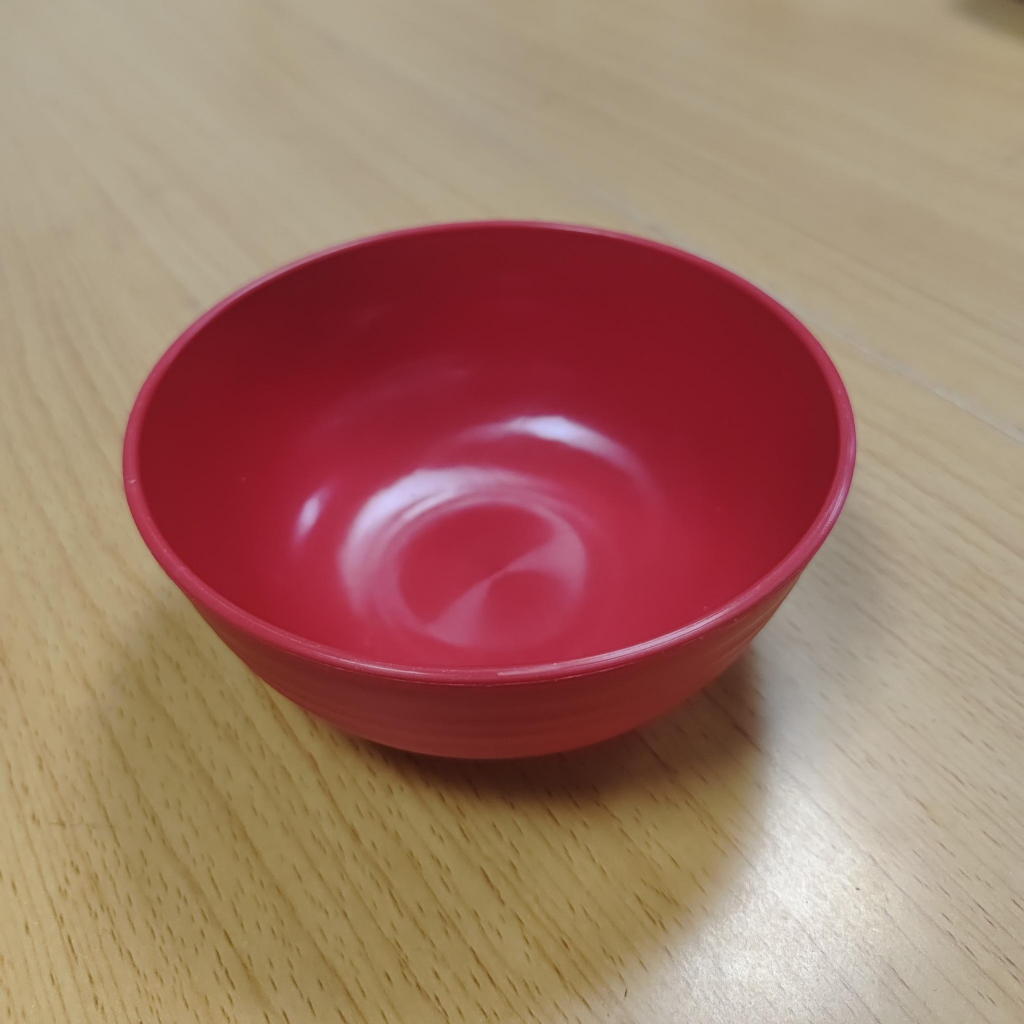} & Round bowl\\[-2pt]
\includegraphics[width=0.0475\textwidth]{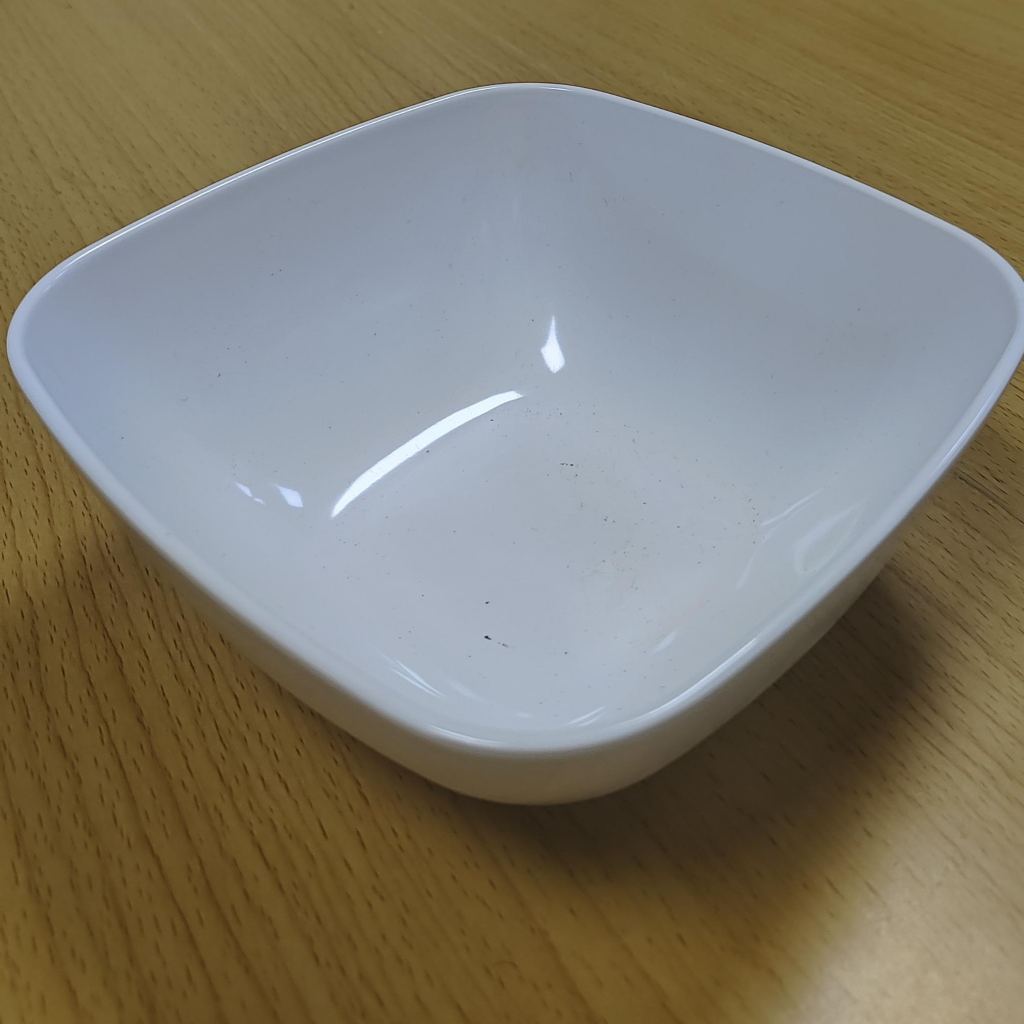} & Serving dish\\[-2pt]
\includegraphics[width=0.0475\textwidth]{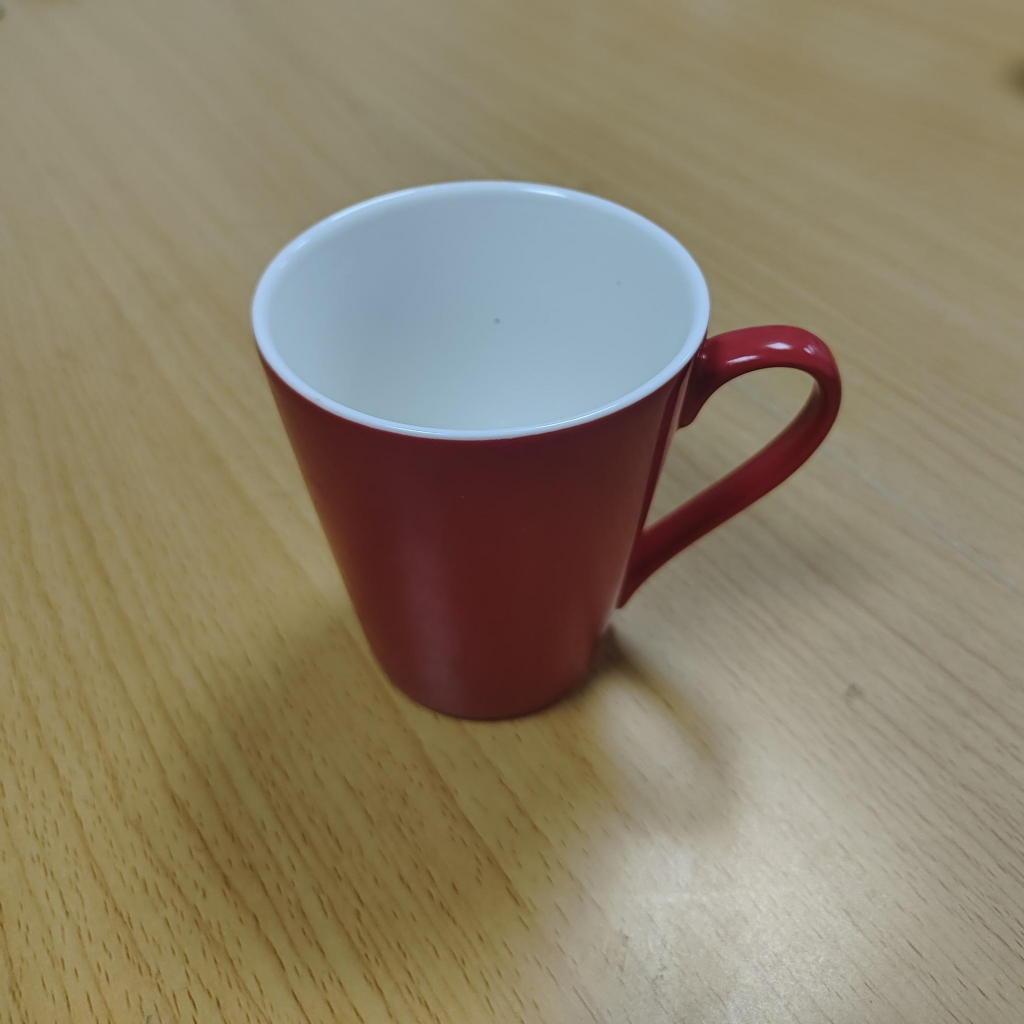} & Mug\\[-2pt]
\includegraphics[width=0.0475\textwidth]{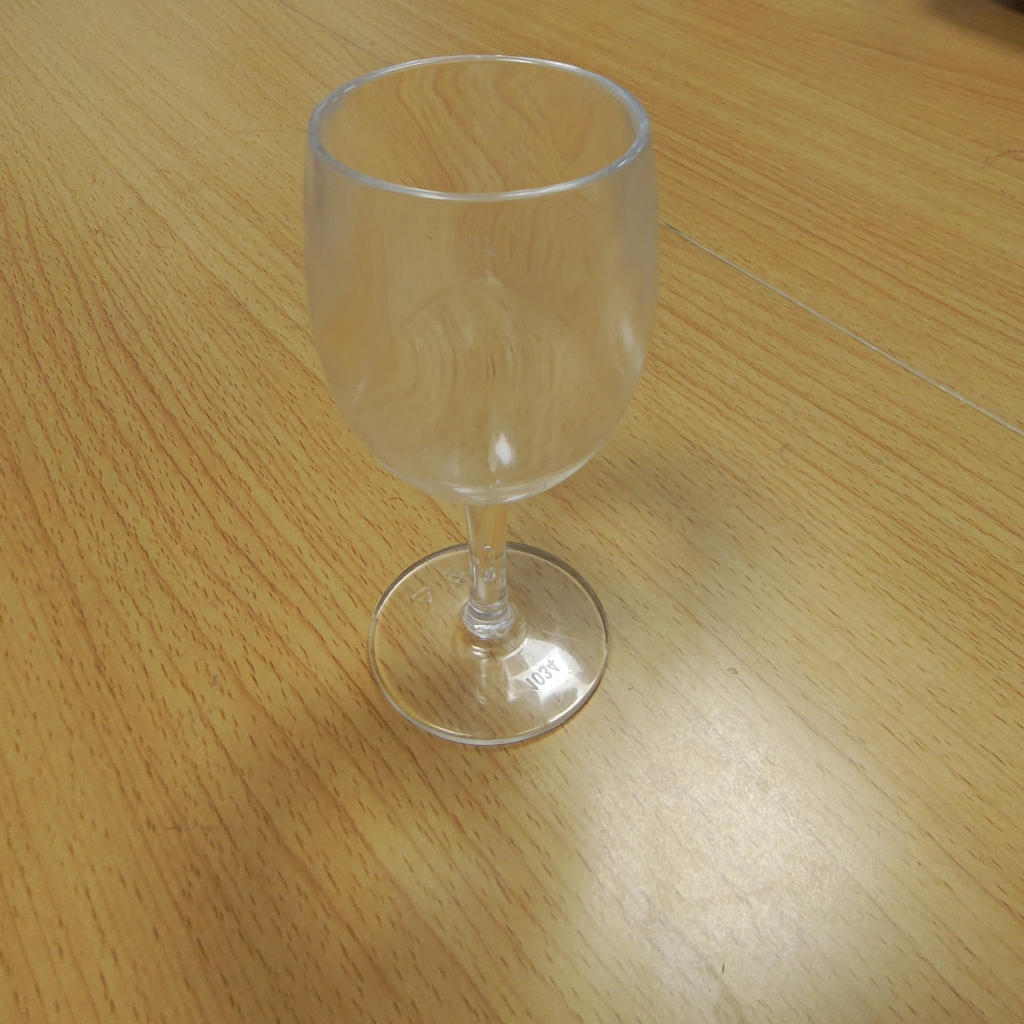} & Wineglass\\[-3pt]
\end{tabular}%
}
\title{Sound2Place: Learning Gentle and Stable Robotic Placement from Contact Audio Rewards}
\author{
    Chenyu Wang\textsuperscript{\rm 1},
    Yidi Li\textsuperscript{\rm 1,2}\corresponding,
    Liang Qin\textsuperscript{\rm 2},
    Yi Shi\textsuperscript{\rm 1},
    Yanwen Guo\textsuperscript{\rm 1,3},\\
    Dimitrios Kanoulas\textsuperscript{\rm 4},
    Weiwei Wan\textsuperscript{\rm 2},
    Kensuke Harada\textsuperscript{\rm 2}
}
\affiliations{
    \textsuperscript{\rm 1}College of Computer Science and Technology, Taiyuan University of Technology\\
    \textsuperscript{\rm 2}Graduate School of Engineering Science, The University of Osaka\\
    \textsuperscript{\rm 3}State Key Laboratory of Novel Software Technology, Nanjing University\\
    \textsuperscript{\rm 4}Department of Computer Science, University College London\\
    liyidi@tyut.edu.cn
}

\begin{document}
\setlength{\abovedisplayskip}{5pt plus 2pt minus 2pt}
\setlength{\belowdisplayskip}{5pt plus 2pt minus 2pt}
\setlength{\abovedisplayshortskip}{4pt plus 2pt minus 2pt}
\setlength{\belowdisplayshortskip}{4pt plus 2pt minus 2pt}

\maketitle

\begin{abstract}
Robotic placement requires not only reaching a feasible pose but also limiting the initial contact impact and suppressing post-release rebound and rocking. These transient contact dynamics are difficult to assess reliably from vision alone. To this end, we propose Sound2Place, a framework that uses contact audio as a shared reward interface for learning gentle and stable placement across simulation and the real world. The proposed contact audio reward evaluates complete placement waveforms using impact loudness, the number of valid contact events, and tail acoustic energy. To make this reward available in simulation, we develop ReCAudio, a reward-consistent contact audio generator that preserves reward-relevant timing and loudness through modulation conditioned on contact timing and
release height, auxiliary onset supervision, and impact-loudness calibration.
Sound2Place further employs gentle-to-stable policy learning, which keeps the reward unchanged while progressively expanding the controllable action dimensions. Generated audio is used only for reward computation in simulation, whereas real microphone recordings provide the same reward during real-world residual adaptation. Experiments in simulation and on a real robot show that the
audio-trained policy achieves 95.00\% overall success under an independent physics-based criterion in simulation and 91.11--93.33\% real-world overall success across four object categories under the audio-based criterion, while remaining robust under visual occlusion.
\end{abstract}

\begin{links}
    \link{Project}{https://sound2place.github.io/Sound2Place}
\end{links}

\section{Introduction}
Robotic placement is fundamental to domestic service, warehouse
handling, and laboratory automation. Beyond reaching a feasible pose, effective placement must be both \emph{gentle} (limiting initial contact impact) and \emph{stable} (settling rapidly without rebound, repeated collisions, or prolonged rocking). Severe impact and unstable settling can damage fragile objects and compromise safety even when the final pose appears correct, motivating gentle and stable robotic placement.

Existing placement methods rely on visual geometry to estimate support
regions and feasible poses~\citep{zhao2025anyplace}, but RGB observations
provide limited evidence about contact dynamics. Impacts, secondary
collisions, and rocking may occur rapidly or be occluded, so a correct
final pose does not necessarily indicate a gentle and stable placement
process. Force and tactile sensing provide more direct contact
measurements~\citep{calandra2017feeling,li2023seehearfeel}, yet
end-effector-mounted sensors lose direct observability after release.
Simulator contact forces and object states aid training, but equivalent signals are often unavailable on real robots, creating a supervision mismatch after transfer.

\begin{figure}[t]
\centering
\includegraphics[width=\columnwidth]{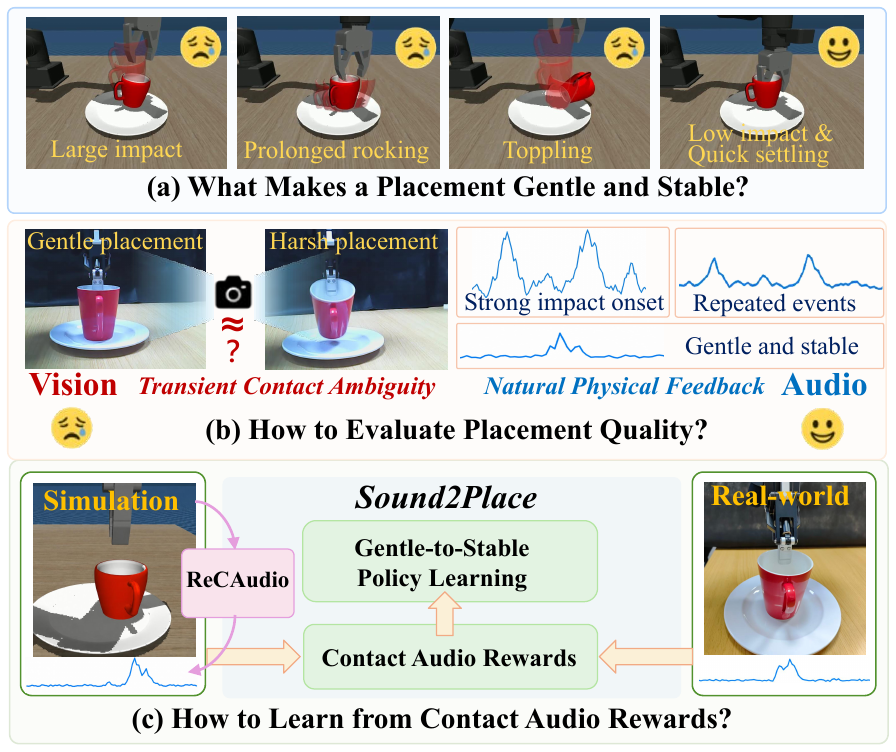}
\caption{Motivation of Sound2Place. Contact audio reveals transient
placement dynamics that are difficult to assess visually and provides
a shared reward interface for gentle and stable placement learning
across simulation and the real world.}
\label{fig:motivation}
\end{figure}

Audio provides complementary information when visual observations are degraded or incomplete~\citep{li2022multimodal,li2025stnet}. Contact audio is a natural physical feedback signal generated by
object--surface interaction. Strong impacts produce high-loudness
onsets, repeated collisions generate multiple acoustic events, and
continued rocking leaves sustained tail energy, allowing both initial contact and post-release settling to be characterized even under visual ambiguity or occlusion. Existing audio-based manipulation methods
generally treat interaction audio as a policy observation or multimodal representation \citep{li2023seehearfeel,liu2025maniwav}. In contrast, we convert the placement waveform into an explicit episode-level reward and apply the same waveform analysis to generated audio in simulation and microphone recordings on the real robot, establishing a shared cross-domain reward interface (Figure~\ref{fig:motivation}).

Realizing this interface in simulation is challenging because standard physics simulators do not generate microphone-level contact audio. While general audio generators produce perceptually plausible sounds, errors in contact timing, event count, impact or height-dependent loudness, and tail activity can directly corrupt the reward; thus, simulation requires waveforms preserving reward-relevant cues rather than perceptual realism alone.

To address these challenges, we propose Sound2Place, a framework for learning gentle and stable robotic placement using contact audio as a
shared reward interface. 
To evaluate the complete placement process, we construct a contact audio reward from impact loudness, the number of valid contact events, and tail acoustic energy, capturing maximum impact, secondary contacts, and post-release
settling. 
To make this reward available in simulation, we develop ReCAudio, a reward-consistent contact audio generator that preserves reward-relevant timing and loudness through contact- and
height-conditioned modulation, auxiliary onset supervision, and impact-loudness calibration. 
To first learn low-impact release and then improve
post-contact stability, Sound2Place progressively expands the controllable action space through gentle-to-stable policy learning. The resulting policy is transferred to the real robot through bounded residual adaptation, using microphone recordings evaluated by the same reward formulation.
The contributions of this paper are as follows:
\begin{itemize}
\item A novel robotic placement framework, Sound2Place, is proposed to use contact audio as a shared reward interface for optimizing placement gentleness and stability across simulation and real-world environments. 

\item A contact audio reward is constructed from impact loudness, the number of valid contact events, and tail acoustic energy to evaluate the complete placement process.

\item A reward-consistent contact audio generator, termed ReCAudio, is developed to generate simulation waveforms that retain the timing and loudness responses required for reliable reward computation. 

\item A gentle-to-stable policy learning strategy with bounded residual adaptation is introduced for simulation training and real-world transfer. Extensive experiments demonstrate improved placement gentleness and stability across multiple objects, including under visual occlusion.
\end{itemize}

\begin{figure*}[t]
\centering
\includegraphics[width=\textwidth]{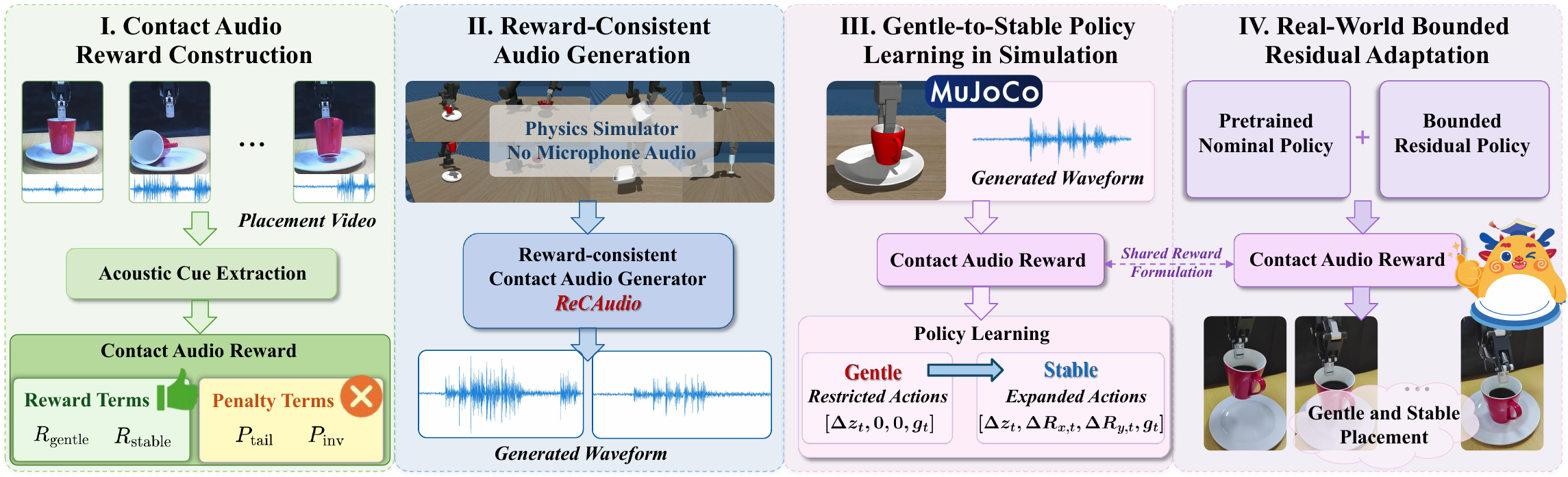}
\caption{Overview of Sound2Place. ReCAudio generates reward-consistent contact audio for gentle-to-stable policy learning in simulation, and the nominal policy undergoes bounded residual adaptation using the same real-world contact audio reward.}
\label{fig:overview}
\end{figure*}

\section{Related Work}
\noindent\textbf{Audio Generation for Physical Interaction. }
Early audio-generation works predicted impact sounds from visual motion and learned
acoustic or audio-visual representations from unlabeled videos
\citep{owens2016visually,aytar2016soundnet,
arandjelovic2017look,owens2018multisensory}.
Visual cues were also used to separate sounds produced by individual
objects
\citep{gao2018separate,zhao2018soundpixels}. Recent conditional generators further improve audio quality through text and video guidance. AudioLDM adopts latent diffusion, Frieren uses rectified flow matching, and MMAudio introduces multimodal joint training with frame-aligned conditioning \citep{liu2023audioldm,wang2024frieren,cheng2025mmaudio}. Generated audio has also been introduced into robot simulation to support multimodal policy learning and real-world transfer \citep{wang2025multigen}. However, these methods mainly optimize perceptual realism, whereas robot reward learning requires accurate contact-event timing, the number of valid contact events, loudness variation, and acoustic decay. A perceptually plausible waveform may therefore produce an incorrect reward. To address this gap, ReCAudio generates reward-consistent contact waveforms for simulation policy learning. 

\noindent\textbf{Audio-Based Learning for Robotic Manipulation. }
Commonly used audio-based manipulation methods treat interaction sound as an observation of material properties, contact events, object states, or task outcomes. Multimodal systems combine vision, audio, and touch to improve manipulation under uncertain or partially observed contact \citep{calandra2017feeling,lee2019visiontouch,li2023seehearfeel}. ManiWAV further learns audio-visual policies for tasks involving contact events, materials, and hidden object states \citep{liu2025maniwav}. Generated audio has also been used in simulation to train multimodal policies without extensive real-world interaction \citep{wang2025multigen}. These studies demonstrate that sound provides useful complementary information when visual evidence is incomplete~\citep{li2026avclnet,li2026gldtracker}. Nevertheless, existing methods mainly use audio as a policy observation or auxiliary representation-learning signal. Sound2Place instead converts the complete contact waveform into an explicit task reward and applies the same waveform analysis to generated simulation audio and real-world microphone recordings. 

\noindent\textbf{Gentle and Stable Robotic Placement.}
Existing placement methods estimate support regions and poses,
avoid collisions, and assess static stability. AnyPlace learns diverse
placements and localizes support regions
\citep{zhao2025anyplace}, while recent methods improve stability through
contact-point robustness or differentiable contact dynamics under
geometric uncertainty
\citep{nadeau2025stable,li2026differentiable}. Force, tactile, and
multimodal feedback further support contact-rich manipulation
\citep{calandra2017feeling,li2023seehearfeel}. Sim-to-real learning
reduces visual and dynamics gaps through domain randomization
or randomized-to-canonical adaptation
\citep{tobin2017domain,peng2018sim,james2019simtosim}, but does not
provide a shared reward for evaluating transient contact quality across
domains. Gentle and stable placement requires coordinated optimization
of release height, timing, and orientation, whose effects may interfere
during direct joint exploration. Moreover, a geometrically feasible final
pose may still follow severe impact, rebound, repeated collisions, or
prolonged rocking. Sound2Place therefore evaluates the complete
release-to-settling process and progressively expands the controllable
action space, first learning low-impact release and then refining contact
geometry and post-contact stability under the same audio reward.

\section{Method}
As shown in Figure~\ref{fig:overview}, Sound2Place uses contact audio as a reward-bearing interface for learning gentle and stable placement. We first construct a contact audio reward that evaluates impact gentleness and post-contact settling from recorded placement waveforms. 
Because standard simulators do not provide microphone-level contact audio, ReCAudio generates reward-consistent waveforms from simulated placement rollouts, which are evaluated by the same reward to train a gentle-to-stable policy. The resulting policy is transferred to the real robot through bounded residual adaptation, with microphone recordings providing real-world reward feedback.

\subsection{Contact-Audio-Rewarded Placement Formulation}
\noindent\textbf{Placement Objective and Policy Formulation.}
We formulate robotic placement as a contact-quality optimization problem. The policy adjusts the release condition and local orientation to reduce the initial impact and promote stable post-contact settling. At time step $t$, the agent observes:
\begin{equation}
o_t=\left(I_t,c_t^{\mathrm{a}}\right),
\end{equation}
where $I_t$ and $c_t^{\mathrm{a}}$ denote the visual observation and available audio signal, respectively. The policy outputs:
\begin{equation}
a_t=
\left[
\Delta z_t,\Delta R_{x,t},\Delta R_{y,t},g_t
\right]
\in[-1,1]^4,
\end{equation}
where $\Delta z_t$ adjusts the release height, $\Delta R_{x,t}$ and
$\Delta R_{y,t}$ refine the end-effector roll and pitch, and $g_t$
controls object release. After release, the complete contact waveform
is converted into an episode-level audio reward.

\noindent\textbf{Event-Centered Acoustic Cue Extraction.}
Given a contact waveform $A\in\mathbb{R}^{T}$, we compute a smoothed
frame-wise root-mean-square (RMS) loudness sequence
$\{L_k\}_{k=1}^{K}$ in decibels. The adaptive event threshold is defined as:
\begin{equation}
\begin{aligned}
L_{\mathrm{noise}}
&=Q_q(\{L_k\}), \qquad
L_{\mathrm{peak}}=\max_k L_k,\\
\tau_{\mathrm{event}}
&=
\max\!\left(
\tau_{\mathrm{floor}},
L_{\mathrm{noise}}+\delta_{\mathrm{noise}},
L_{\mathrm{peak}}-\delta_{\mathrm{peak}}
\right),
\end{aligned}
\end{equation}
where $Q_q(\cdot)$ is the $q$-th quantile,
$\tau_{\mathrm{floor}}$ is the minimum threshold, and
$\delta_{\mathrm{noise}}$ and $\delta_{\mathrm{peak}}$ are margins.
Local maxima above $\tau_{\mathrm{event}}$ are detected, with nearby events merged by retaining the louder peak. The valid contact-event set is defined as:
\begin{equation}
E=\{e_i\}_{i=1}^{N_{\mathrm{event}}},
\qquad
N_{\mathrm{event}}=|E|,
\end{equation}
where $e_i$ occurs at time $t_i$. For each event, we define an impact window $W_{\mathrm{impact}}(e_i)$ centered at $t_i$ and a non-overlapping tail window $W_{\mathrm{tail}}(e_i)$. The acoustic cues are calculated as:
\begin{equation}
\begin{aligned}
L_{\mathrm{impact}}
&=
\max_{e_i\in E}
\operatorname{RMS}_{\mathrm{dB}}
\left(A|_{W_{\mathrm{impact}}(e_i)}\right),\\
L_{\mathrm{tail}}
&=
\max_{e_i\in E}
\operatorname{RMS}_{\mathrm{dB}}
\left(A|_{W_{\mathrm{tail}}(e_i)}\right),
\end{aligned}
\end{equation}
where $A|_W$ denotes the waveform segment within $W$.
Together, $L_{\mathrm{impact}}$, $N_{\mathrm{event}}$, and
$L_{\mathrm{tail}}$ characterize maximum impact loudness, repeated contacts, and residual acoustic activity, respectively. 

\begin{figure*}[t]
\centering
\includegraphics[width=\textwidth]{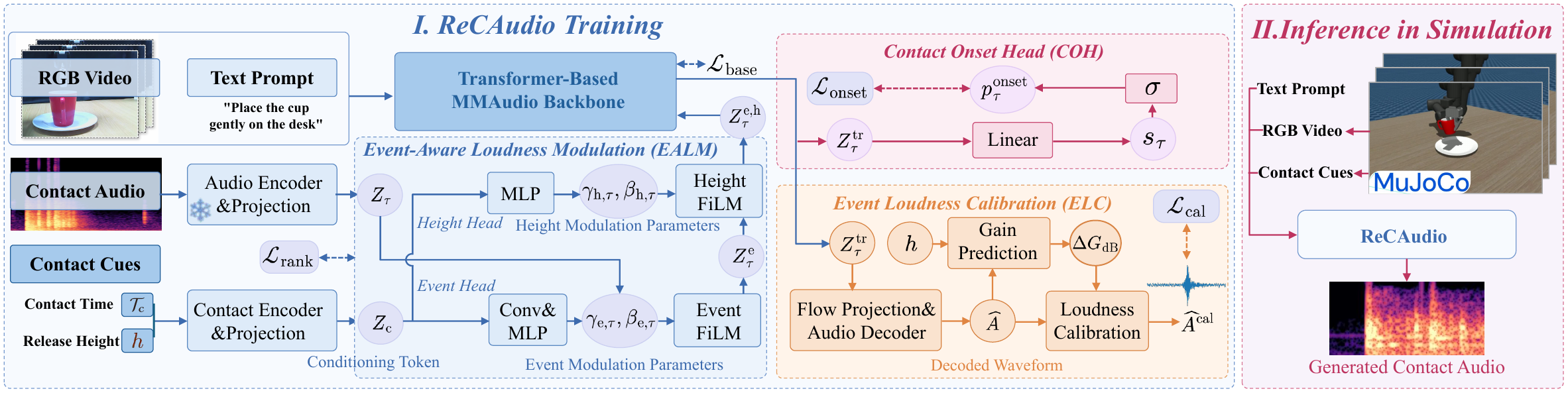}
\caption{Overview of ReCAudio. EALM models event and height-dependent
loudness, COH provides auxiliary onset supervision, ELC calibrates
impact loudness. At inference, ReCAudio generates reward-consistent
contact audio for simulated rollouts.}
\label{fig:recaudio}
\end{figure*}

\noindent\textbf{Contact Audio Reward.}
The extracted cues are converted into a reward for impact gentleness and post-contact settling. To reject silent or spurious waveforms, we define the acoustic-validity gate as follows:
\begin{equation}
G_{\mathrm{aud}}
=\mathbbm{I}
\left[
N_{\mathrm{event}}>0
\land
L_{\mathrm{impact}}\geq\tau_{\min}
\right],
\end{equation}
where $\tau_{\min}$ is the minimum loudness of a valid contact event.
Impact and tail loudness are then inversely mapped to $[0,1]$:
\begin{equation}
\begin{aligned}
S_{\mathrm{impact}}
&=
G_{\mathrm{aud}}
\operatorname{clip}
\left(
\frac{
\theta_{\mathrm{imp}}^{\mathrm{high}}-L_{\mathrm{impact}}
}{
\theta_{\mathrm{imp}}^{\mathrm{high}}
-\theta_{\mathrm{imp}}^{\mathrm{low}}
},
0,1
\right),\\
S_{\mathrm{tail}}
&=
G_{\mathrm{aud}}
\operatorname{clip}
\left(
\frac{
\theta_{\mathrm{tail}}^{\mathrm{high}}-L_{\mathrm{tail}}
}{
\theta_{\mathrm{tail}}^{\mathrm{high}}
-\theta_{\mathrm{tail}}^{\mathrm{low}}
},
0,1
\right),\\
S_{\mathrm{gentle}}
&=
\alpha S_{\mathrm{impact}}
+
(1-\alpha)S_{\mathrm{tail}}.
\end{aligned}
\end{equation}
Here, $\operatorname{clip}(\cdot)$ is the clipping operator, the
$\theta$ terms are calibrated loudness anchors, and $\alpha$ balances impact and tail loudness.
The contact audio reward combines gentleness, single-event stability, tail activity, and audio validity:
\begin{equation}
\begin{aligned}
R_{\mathrm{gentle}}
&=10\left(2S_{\mathrm{gentle}}-1\right),\\
R_{\mathrm{stable}}
&=10G_{\mathrm{aud}}
\mathbbm{I}\!\left[N_{\mathrm{event}}=1\right],\\
P_{\mathrm{tail}}
&=10G_{\mathrm{aud}}\left(1-S_{\mathrm{tail}}\right),\\
P_{\mathrm{inv}}
&=6\left(1-G_{\mathrm{aud}}\right),\\
R_{\mathrm{audio}}
&=
R_{\mathrm{gentle}}
+
R_{\mathrm{stable}}
-
P_{\mathrm{tail}}
-
P_{\mathrm{inv}}.
\end{aligned}
\end{equation}
Here, $R_{\mathrm{stable}}$ rewards a single valid contact event as an indicator of limited rebound or secondary contact, while $P_{\mathrm{tail}}$ penalizes low-impact placements with prolonged rocking.

\subsection{Reward-Consistent Contact Audio Generation}
Standard simulators do not provide the microphone-level contact
waveforms required by the audio reward, while generic video-to-audio
models may distort reward-relevant timing and loudness. We therefore
propose ReCAudio, a reward-consistent contact audio generator that uses a pretrained MMAudio model~\citep{cheng2025mmaudio} as its generative backbone and introduces reward-oriented conditioning, onset supervision, and loudness calibration. As shown in Figure~\ref{fig:recaudio}, given a placement video, text prompt, valid contact-event times
$\mathcal{T}_c=\{t_i\}_{i=1}^{N_{\mathrm{event}}}$, and normalized
release height $h$, ReCAudio generates placement sounds that preserve the timing and loudness cues required for reward computation.

\noindent\textbf{Event-Aware Loudness Modulation (EALM).}
Because the contact audio reward depends on event timing and impact
loudness, ReCAudio conditions audio generation on the contact-event
times and the normalized release height. A contact encoder maps
$(\mathcal{T}_{\mathrm{c}},h)$ to conditioning token
$Z_{\mathrm{c}}$. Event and height heads then predict time-dependent Feature-wise Linear Modulation (FiLM) parameters $(\gamma_{\mathrm{e},\tau},\beta_{\mathrm{e},\tau})$
and $(\gamma_{\mathrm{h},\tau},\beta_{\mathrm{h},\tau})$ to localize
contact responses and regulate their loudness, respectively. Given the audio token $Z_\tau$ at temporal position $\tau$, EALM applies:
\begin{equation}
\begin{aligned}
Z_\tau^{\mathrm{e}}
&=
\left(1+\gamma_{\mathrm{e},\tau}\right)\odot Z_\tau
+\beta_{\mathrm{e},\tau},\\
Z_\tau^{\mathrm{e,h}}
&=
\left(1+\gamma_{\mathrm{h},\tau}\right)\odot Z_\tau^{\mathrm{e}}
+\beta_{\mathrm{h},\tau}.
\end{aligned}
\label{eq:ealm}
\end{equation}
Event modulation aligns the generated responses with the specified
event in $\mathcal{T}_{\mathrm{c}}$, while height modulation
adjusts overall impact loudness without disrupting the temporal
structure.

\noindent\textbf{Reward-Aligned Onset and Loudness Calibration.}
Residual timing and loudness errors after EALM may still distort the
audio reward. We therefore introduce a Contact Onset Head (COH) and
Event Loudness Calibration (ELC) for explicit refinement.
Given each Transformer output token $Z_{\tau}^{\mathrm{tr}}$, COH
predicts the contact-onset probability:
\begin{equation}
s_\tau
=
W_{\mathrm{onset}}Z_{\tau}^{\mathrm{tr}}
+b_{\mathrm{onset}},
\qquad
p_\tau^{\mathrm{onset}}
=
\sigma(s_\tau).
\end{equation}
The onset loss $\mathcal{L}_{\mathrm{onset}}$ uses frame-wise targets
derived from $\mathcal{T}_{\mathrm{c}}$ to preserve the specified event
locations. COH serves only as an auxiliary training head and is removed
during inference.

\begin{figure}[!t]
    \centering
    \includegraphics[width=\columnwidth]{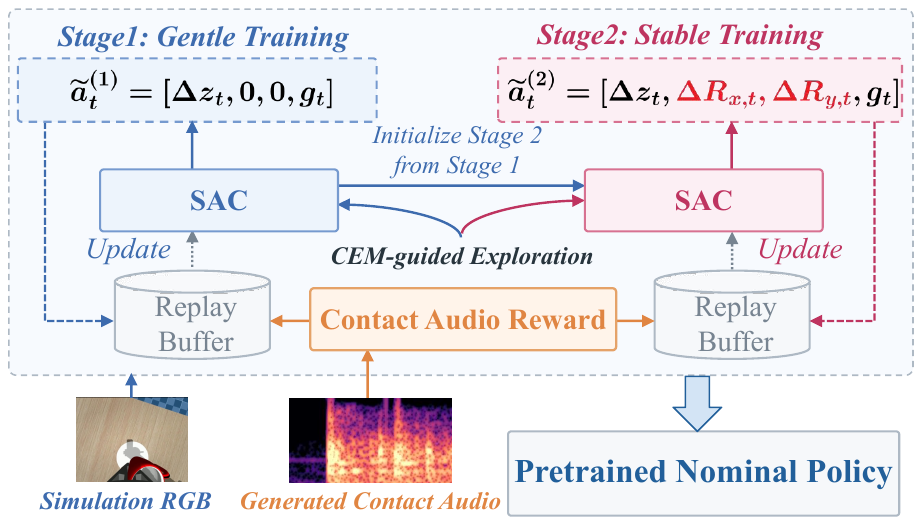}
    \caption{Overview of gentle-to-stable policy learning.}
    \label{fig:G2S-SAC}
\end{figure}

\begin{table*}[!t]
\centering
\scriptsize
\setlength{\tabcolsep}{0.15pt}
\renewcommand{\arraystretch}{0.96}
\setlength{\aboverulesep}{0pt}
\setlength{\belowrulesep}{0pt}

\begin{tabularx}{\textwidth}{
@{}
>{\raggedright\arraybackslash}p{0.12\textwidth}
Q{1.10}Q{1.10}Q{1.10}Q{1.10}Q{1.10}
Q{0.75}Q{1.10}Q{0.75}Q{0.95}Q{0.95}
@{}
}
\tighttoprule

\rowcolor{tablehead}
&
\multicolumn{6}{c}{\textbf{Temporal/Event}}
&
\multicolumn{1}{c}{\textbf{Loudness}}
&
\multicolumn{3}{c}{\textbf{Perceptual/Semantic}}
\\

\cmidrule(lr){2-7}
\cmidrule(lr){8-8}
\cmidrule(lr){9-11}

\rowcolor{tablehead}
\textbf{Model}
&
\shortstack[c]{\textbf{Onset MAE}\\\textbf{(ms)}$\downarrow$}
&
\shortstack[c]{\textbf{Acc@20ms}\\\textbf{(\%)}$\uparrow$}
&
\shortstack[c]{\textbf{Acc@80ms}\\\textbf{(\%)}$\uparrow$}
&
\shortstack[c]{\textbf{Acc@100ms}\\\textbf{(\%)}$\uparrow$}
&
\shortstack[c]{\textbf{Event F1}\\\textbf{(\%)}$\uparrow$}
&
\multicolumn{1}{c}{\textbf{DeSync} $\downarrow$}
&
\shortstack[c]{\textbf{Loudness MAE}\\\textbf{(dB)}$\downarrow$}
&
\multicolumn{1}{c}{\textbf{FAD} $\downarrow$}
&
\multicolumn{1}{c}{\textbf{CLAP-A} $\uparrow$}
&
\multicolumn{1}{c}{\textbf{IB-Score} $\uparrow$}
\\

\tightmidrule

\rowcolor{bestrow}
\textbf{ReCAudio (ours)}
&
\textbf{7.01/1.61}
&
\textbf{\tightpair{94.90}{100.00}}
&
\textbf{\tightpair{100.00}{100.00}}
&
\textbf{\tightpair{100.00}{100.00}}
&
\textbf{\tightpair{100.00}{100.00}}
&
\textbf{0.05/0.01}
&
\textbf{0.80/0.71}
&
\textbf{0.88/0.74}
&
\textbf{30.25/37.25}
&
\textbf{13.62/23.09}
\\

FoleyCrafter
& 86.23/81.01
& 12.10/20.06
& 46.50/30.57
& 56.69/44.27
& 13.59/0.62
& 0.57/0.54
& 15.91/29.17
& 1.02/1.40
& -2.81/-0.38
& 10.27/11.19
\\

FRIEREN
& 98.03/98.87
& 9.87/0.32
& 35.35/24.20
& 46.18/43.63
& 18.91/0.50
& 0.65/0.66
& 18.93/52.79
& 1.20/1.32
& -3.34/-7.59
& 9.24/13.27
\\

MultiGen
& \tightpair{112.81}{107.76}
& 6.69/5.10
& 25.48/27.07
& 31.85/35.99
& 8.67/31.77
& 0.75/0.72
& 12.62/16.90
& 0.99/0.89
& 13.19/21.62
& 12.91/15.11
\\

MMAudio
& 108.05/69.72
& 0.00/3.82
& 28.03/62.74
& 54.46/63.38
& 28.59/40.00
& 0.72/0.46
& 17.04/21.43
& 1.33/1.24
& -8.95/-2.06
& 11.62/16.23
\\

\tightbottomrule
\end{tabularx}
\caption{Comparison of contact-audio generation methods.
Slash-separated values denote simulation/real-world results.}
\label{tab:audio_generation}
\end{table*}

ELC calibrates the primary-impact loudness of the decoded waveform
$\widehat{A}=\{\widehat{A}_t\}_{t=1}^{T}$. Given $\widehat{A}$ and the
normalized release height $h$, an MLP predicts the gain correction
$\Delta G_{\mathrm{dB}}=f_{\mathrm{cal}}(\widehat{A},h)$. Using the
Gaussian weight
$w_{\mathrm{p}}(t)=
\exp[-(t-t_{\mathrm{p}})^2/(2\sigma_{\mathrm{g}}^2)]$
centered at the primary impact time $t_{\mathrm{p}}$, the calibrated
waveform is
\begin{equation}
\widehat{A}^{\mathrm{cal}}_t
=
\operatorname{SoftLimit}\!\left(
10^{w_{\mathrm{p}}(t)\Delta G_{\mathrm{dB}}/20}
\widehat{A}_t
\right).
\label{eq:elc}
\end{equation}
The temporally localized gain correction calibrates primary-impact loudness while limiting distortion of secondary contact events and excessive waveform amplitudes.

\noindent\textbf{Training Objective.}
MMAudio's conditional flow-matching loss $\mathcal{L}_{\mathrm{base}}$ is retained to preserve generation quality. 
For COH, event times in $\mathcal{T}_{\mathrm{c}}$ are mapped to audio-token positions as Gaussian soft labels. 
The onset loss $\mathcal{L}_{\mathrm{onset}}$ uses positively weighted focal BCE and an invalid-region penalty to promote correct event responses and suppress false activations.
For ELC, $\mathcal{L}_{\mathrm{cal}}$ applies a Huber loss between the
primary-impact RMS loudness of the calibrated and real waveforms,
measured using the same event-centered dB criterion as the audio reward.
The ranking loss $\mathcal{L}_{\mathrm{rank}}$ promotes louder contact
events for higher releases. The overall objective is:
\begin{equation}
\mathcal{L}_{\mathrm{a}}
=
\mathcal{L}_{\mathrm{base}}
+\lambda_{\mathrm{onset}}\mathcal{L}_{\mathrm{onset}}
+\lambda_{\mathrm{cal}}\mathcal{L}_{\mathrm{cal}}
+\lambda_{\mathrm{rank}}\mathcal{L}_{\mathrm{rank}}.
\label{eq:recaudio_loss}
\end{equation}

\subsection{Gentle-to-Stable (G2S) Policy Learning}

ReCAudio provides contact waveforms for simulated rollouts, enabling a
two-stage gentle-to-stable curriculum as shown in Figure~\ref{fig:G2S-SAC}. In simulation, the policy observes $o_t=(I_t,c_t^{\mathrm{a}})$ with
$c_t^{\mathrm{a}}=\mathbf{0}$ during simulated policy execution.
After each rollout, ReCAudio generates
$\widehat{A}^{\mathrm{cal}}_t$ to compute the episode reward
$R_{\mathrm{audio}}$. Both stages use Soft Actor-Critic (SAC) ~\citep{haarnoja2018sac} with the
same reward but different action dimensions:
{\small
\begin{flalign}
&\widetilde{a}_t^{(1)}
=
[\Delta z_t,0,0,g_t],
\;
\widetilde{a}_t^{(2)}
=
[\Delta z_t,\Delta R_{x,t},\Delta R_{y,t},g_t].
&&
\end{flalign}
}
The gentle stage restricts exploration to release height and gripper
timing, allowing SAC to reduce impact loudness first. Once the calibrated
gentleness criterion is met, the stable stage initializes from the learned
policy and activates roll and pitch adjustments to reduce rocking, rebound,
and secondary contacts, while $\Delta z_t$ and $g_t$ remain trainable
within reduced ranges. This curriculum decomposes coupled optimization
into gentle release and stable settling. Both use Cross-Entropy Method (CEM)-guided
exploration~\citep{pourchot2019cemrl}, which evaluates candidates using
$R_{\mathrm{audio}}$ and adds transitions to the SAC replay buffer. Same
configuration is used for simulation and real-world adaptation.

\subsection{Real-World Bounded Residual Adaptation}

To compensate for simulation-to-real discrepancies, we freeze the
simulation-trained policy as a nominal controller and optimize only a
bounded residual policy on the real robot. Given
$o_t^{\mathrm{real}}=(I_t,c_t^{\mathrm{a}})$, where
$c_t^{\mathrm{a}}$ is a recent audio window ending at time $t$, the nominal and
residual policies output $a_t^{\mathrm{nom}}$ and
$\delta a_t\in[-1,1]^4$. The executed action is:
\begin{equation}
a_t^{\mathrm{real}}
=
\operatorname{clip}\!\left(
a_t^{\mathrm{nom}}
+
b^{(s)}\odot\delta a_t,
-1,1
\right),
\label{eq:real_residual}
\end{equation}
where $b^{(s)}$ specifies stage-dependent residual bounds. The residual
SAC policy adjusts motion and the gripper gate within these bounds.
Adaptation follows the gentle-to-stable order: residuals for
$\Delta z_t$ and $g_t$ are enabled first, followed by roll and pitch
after the gentleness criterion is met, while release variables retain
reduced bounds. Recent audio serves as policy input. The post-release waveform is evaluated with the same event extraction and $R_{\mathrm{audio}}$ as in simulation.



\section{Experiments}
\subsection{Experimental Setup}
\noindent\textbf{Datasets and Evaluation Protocols. }
To train and evaluate the proposed ReCAudio, 300
paired real-world samples are collected, each comprising a complete
placement video, synchronized contact audio, contact-event timestamps,
and a release height. The samples are split by video into 240 training, 30 validation, and 30 test samples. Although object categories and release heights may overlap across splits, individual samples remain disjoint. Simulation-side audio evaluation uses 314 MuJoCo placement videos of two objects, with release heights randomly sampled from $[0,0.2]$~m. Real-world evaluation involves a round bowl, serving dish, mug, and wineglass, with three groups of 30 trials for each.

\noindent\textbf{Implementation Details.}
All audio is mono at 44.1~kHz, and ReCAudio generates 3s waveforms. 
RMS loudness uses a
20ms frame, 5ms hop, and five-frame boxcar smoothing. 
Event detection
sets $q$ to 0.35, $\tau_{\mathrm{floor}}$ to $-44$~dBFS,
$\delta_{\mathrm{noise}}$ to 7~dB, $\delta_{\mathrm{peak}}$ to 18~dB,
and $\delta_{\mathrm{merge}}$ to 0.12~s. Impact and tail windows are
$[t_i-0.10,t_i+0.10]$~s and $[t_i+0.10,t_i+0.34]$~s. 
The threshold
$\tau_{\min}$ is the mean impact loudness of five calibration contacts
minus 7~dB. The anchors
$\theta_{\mathrm{imp}}^{\mathrm{low}}$,
$\theta_{\mathrm{imp}}^{\mathrm{high}}$,
$\theta_{\mathrm{tail}}^{\mathrm{low}}$, and
$\theta_{\mathrm{tail}}^{\mathrm{high}}$ use the 75th percentile of
gentle impacts, 25th percentile of harsh impacts, 75th percentile of
stable tails, and 25th percentile of rocking tails, respectively.
The weight $\alpha$ is set to 0.8. 
All acoustic parameters are calibrated
on an independent real-world set and fixed thereafter. 
ReCAudio is
fine-tuned for 50,000 iterations on four NVIDIA GeForce RTX 4090 GPUs
using 8-bit AdamW, with learning rate $1\times10^{-4}$, weight decay
$1\times10^{-6}$, and batch size 2. The weights
$\lambda_{\mathrm{onset}}$, $\lambda_{\mathrm{cal}}$, and
$\lambda_{\mathrm{rank}}$ are set to 1.2, 0.12, and 0.15. 
SAC uses discount factor 0.99, target-update coefficient 0.005, actor and temperature learning rates $1\times10^{-4}$, critic learning rate $3\times10^{-4}$, batch size 256, replay-buffer capacity 30,000.
The stable stage begins when 18 of the latest 20 valid rollouts satisfy
the gentle criterion. CEM uses an initial variance of 0.09 and four
single-step candidates. During adaptation, residual bounds are 3~mm for
vertical translation, $[-1,1]$ for the gripper gate, and
$1.5^{\circ}$ per step for stable-stage roll and pitch. Adaptation stops
after 19 of the latest 20 successes, 19 failures, or 20 rounds. Simulation uses ROBOTIS OMY in MuJoCo, and real-world experiments use a
DOBOT CR5-A.
More details are provided in the supplementary material.

\noindent{\textbf{Evaluation Metrics.}} 
The audio quality is evaluated using Onset MAE,
Acc@20/80/100~ms, event F1, height--loudness ~$\rho$, and Loudness
MAE, measuring event timing, event consistency, height-dependent loudness, and impact-loudness accuracy. DeSync, Fr\'echet Audio Distance
(FAD), CLAP-A, and ImageBind (IB) score assess audiovisual synchronization,
perceptual quality, and semantic alignment ~\citep{iashin2024synchformer,kilgour2019fad,
elizalde2023clap,girdhar2023imagebind}. Policy performance is
reported by accumulated reward, drop height, and gentle, stable, and
overall success rates. Gentle success requires active
$G_{\mathrm{aud}}$,
$L_{\mathrm{impact}}\leq\theta_{\mathrm{imp}}^{\mathrm{low}}$, and
$L_{\mathrm{tail}}\leq\theta_{\mathrm{tail}}^{\mathrm{low}}$, stable
success requires active $G_{\mathrm{aud}}$ and
$N_{\mathrm{event}}=1$, overall success requires both criteria.


\begin{figure}[!t]
\centering
\includegraphics[width=\columnwidth]
{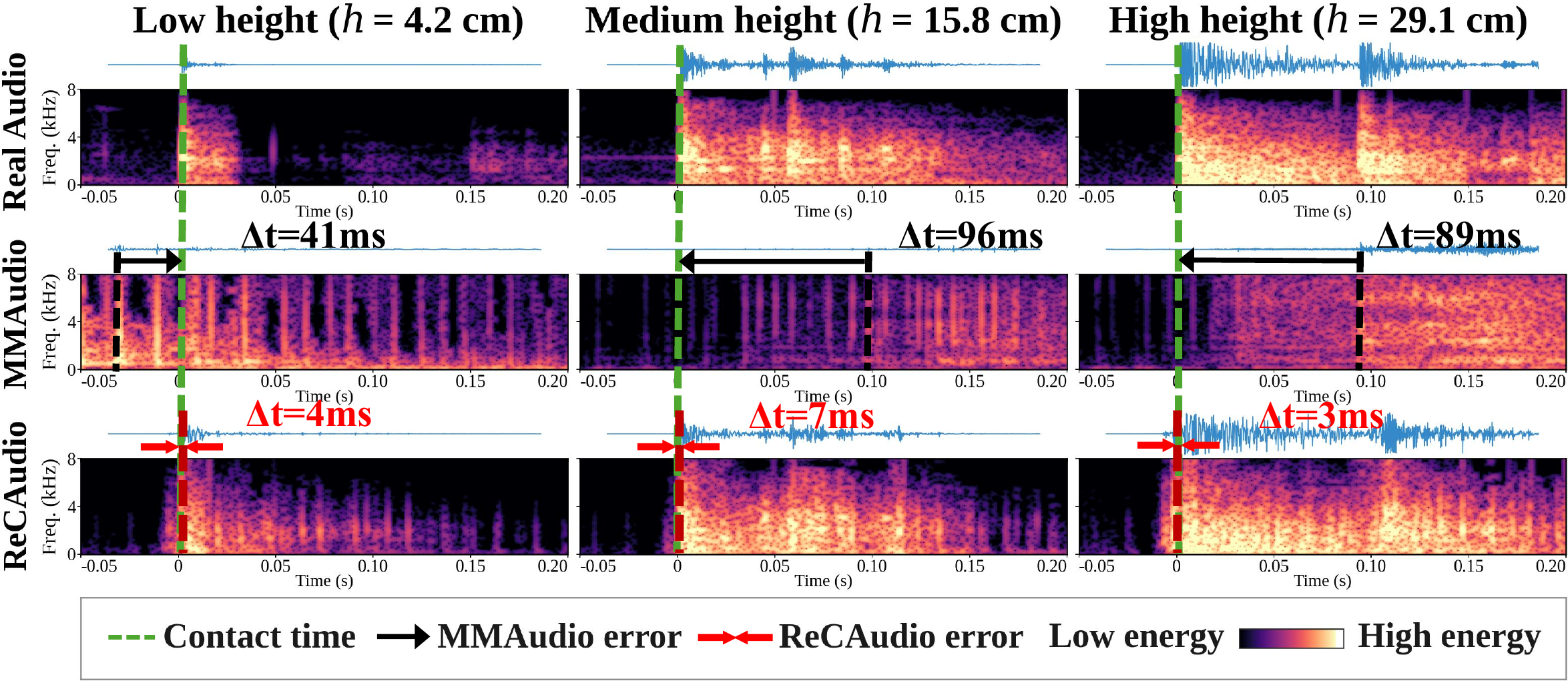}
\caption{Contact-event timing and energy responses of
MMAudio and ReCAudio compared with real audio.}
\label{fig:audio_alignment}
\end{figure}

\begin{table}[!t]
\centering
\scriptsize

\setlength{\tabcolsep}{0.3pt}
\renewcommand{\arraystretch}{0.96}
\setlength{\aboverulesep}{0pt}
\setlength{\belowrulesep}{0pt}

\begin{tabularx}{\columnwidth}{
>{\raggedright\arraybackslash}l
*{4}{>{\centering\arraybackslash}X}
}
\tighttoprule

\rowcolor{tablehead}
\textbf{Model}
&
\shortstack[c]{
\textbf{Onset MAE}\\
\textbf{(ms)}$\downarrow$
}
&
\shortstack[c]{
\textbf{Event F1}\\
\textbf{(\%)}$\uparrow$
}
&
\shortstack[c]{
\textbf{Height--}\\
\textbf{loudness}~$\rho\uparrow$
}
&
\shortstack[c]{
\textbf{Loudness}\\
\textbf{MAE (dB)}$\downarrow$
}
\\

\tightmidrule

\rowcolor{bestrow}
\textbf{ReCAudio (ours)}
& \textbf{7.01/1.61}
& \textbf{100.00/100.00}
& \textbf{0.95/0.97}
& \textbf{0.80/0.71}
\\

MMAudio
& 108.05/69.72
& 28.59/40.00
& 0.74/0.10
& 17.04/21.43
\\

w/o COH
& 131.32/55.98
& 12.74/13.81
& 0.83/0.81
& 4.15/3.93
\\

w/o EALM
& 7.02/1.61
& 100.00/100.00
& 0.46/0.48
& 2.56/2.47
\\

w/o ELC
& 6.56/1.61
& 100.00/100.00
& 0.87/0.84
& 4.32/4.08
\\

w/o onset loss
& 55.89/115.15
& 82.48/71.56
& 0.92/0.94
& 5.67/5.23
\\

w/o calibration loss
& 43.28/17.79
& 89.17/86.05
& 0.94/0.97
& 13.47/10.35
\\

w/o height-rank loss
& 16.09/7.88
& 94.90/96.94
& 0.82/0.78
& 10.01/10.40
\\

\tightbottomrule
\end{tabularx}

\caption{Ablation of ReCAudio components and objectives.
Slash-separated values denote simulation/real-world results.}
\label{tab:audio_ablation}
\end{table}

\subsection{Reward-Consistent Contact Audio Generation}
\noindent\textbf{Comparison with State-of-the-Art Methods. }
Table~\ref{tab:audio_generation} compares ReCAudio with four models:
FoleyCrafter~\citep{zhang2026foleycrafter},
FRIEREN~\citep{wang2024frieren},
MultiGen~\citep{wang2025multigen}, and
MMAudio~\citep{cheng2025mmaudio}.
Real-world metrics use paired recordings, simulation event metrics use
MuJoCo metadata, and Loudness MAE uses real-calibrated condition-level
targets. Because ReCAudio is conditioned on $\mathcal{T}_{\mathrm{c}}$,
onset and event metrics measure adherence to specified contacts.
ReCAudio achieves the lowest Onset MAE of 7.01/1.61~ms, perfect Event
F1, and 100\% Acc@80/100~ms. It reduces Loudness MAE to 0.80/0.71~dB
and DeSync to 0.05/0.01, while obtaining the best FAD, CLAP-A, and
ImageBind scores. Thus, ReCAudio preserves reward-critical timing and
loudness without sacrificing perceptual or semantic quality.
Figure~\ref{fig:audio_alignment} shows that, across low, medium, and high
release heights, ReCAudio reduces MMAudio's onset errors from
41/96/89~ms to 4/7/3~ms while reproducing the height-dependent increase
in contact energy in real audio.

\noindent\textbf{Component and Objective Ablations. }
Table~\ref{tab:audio_ablation} shows that COH mainly improves event
timing and detection, EALM preserves height-dependent loudness, and ELC
reduces absolute loudness error. The loss ablations show consistent
effects across both simulation and real-world settings:
$\mathcal{L}_{\mathrm{onset}}$ supports event localization,
$\mathcal{L}_{\mathrm{cal}}$ calibrates impact loudness, and
$\mathcal{L}_{\mathrm{rank}}$ preserves the height--loudness ordering.

\noindent\textbf{Downstream Policy Utility.}
To verify that reward-consistent audio improves policy learning, we
compare rewards from different audio generators. Policies use identical
SAC configurations and are trained for 1,000 episodes and evaluated over
300 episodes. As shown in Table~\ref{tab:policy_audio}, ReCAudio achieves
92.00\% overall success and the lowest drop height of 1.12~mm, whereas
the other generators yield near-zero overall success. Their large timing,
event-count, and loudness errors produce invalid or misleading rewards
under strict contact-audio criteria, preventing effective policy
optimization. This reflects insufficient fidelity in reward-relevant cues
rather than poor general audio quality.


\begin{table}[!t]
\centering
\scriptsize

\setlength{\tabcolsep}{0.3pt}
\renewcommand{\arraystretch}{1.06}
\setlength{\aboverulesep}{0pt}
\setlength{\belowrulesep}{0pt}

\begin{tabularx}{\columnwidth}{
@{}
>{\raggedright\arraybackslash}p{0.34\columnwidth}
*{3}{>{\centering\arraybackslash}X}
@{}p{4pt}@{}
>{\centering\arraybackslash}X
>{\centering\arraybackslash}p{0.16\columnwidth}
@{}
}
\tighttoprule

\rowcolor{tablehead}
&
\multicolumn{3}{c}{\textbf{Policy success}}
&
&
\multicolumn{2}{c}{\textbf{Contact quality}}
\\

\hhline{>{\arrayrulecolor{tablehead}}->{\arrayrulecolor{black}}--->{\arrayrulecolor{tablehead}}->{\arrayrulecolor{black}}--}
\arrayrulecolor{black}

\rowcolor{tablehead}
\textbf{Reward audio generator}
&
\shortstack[c]{
\textbf{Gentle}\\
\textbf{(\%)}$\uparrow$
}
&
\shortstack[c]{
\textbf{Stable}\\
\textbf{(\%)}$\uparrow$
}
&
\shortstack[c]{
\textbf{Overall}\\
\textbf{(\%)}$\uparrow$
}
&
&
\mbox{\textbf{Reward}~$\uparrow$}
&
\shortstack[c]{
\textbf{Drop height}\\
\textbf{(mm)}$\downarrow$
}
\\

\arrayrulecolor{black}
\tightmidrule

\rowcolor{bestrow}
\textbf{ReCAudio (ours)}
& \textbf{98.67}
& \textbf{93.33}
& \textbf{92.00}
&
& \textbf{18.60}
& \textbf{1.12}
\\

MMAudio
& 2.67
& 3.33
& 0.67
&
& -10.85
& 62.14
\\

FoleyCrafter
& 0.00
& 0.33
& 0.00
&
& -11.06
& 60.38
\\

FRIEREN
& 0.00
& 0.00
& 0.00
&
& -9.94
& 56.26
\\

MultiGen
& 6.67
& 3.67
& 2.33
&
& -10.51
& 61.27
\\

\arrayrulecolor{black}
\tightbottomrule
\end{tabularx}

\caption{Downstream policy performance using rewards extracted from
different audio-generation models.}
\label{tab:policy_audio}
\end{table}

\begin{table}[!t]
\centering
\scriptsize

\setlength{\tabcolsep}{2.8pt}
\renewcommand{\arraystretch}{1.12}
\setlength{\aboverulesep}{0pt}
\setlength{\belowrulesep}{0pt}

\begin{tabularx}{\columnwidth}{
>{\raggedright\arraybackslash}p{0.31\columnwidth}
YY
}
\tighttoprule

\rowcolor{tablehead}
\textbf{Policy training signal}
&
\shortstack[c]{
\textbf{Audio-based evaluation}\\
\textbf{(gentle/stable/overall)}
}
&
\shortstack[c]{
\textbf{Physics-based evaluation}\\
\textbf{(gentle/stable/overall)}
}
\\

\tightmidrule

Contact audio reward
& 98.33/96.67/96.67
& 98.33/96.67/95.00
\\

MuJoCo physics reward
& 100.00/98.33/98.33
& 100.00/100.00/100.00
\\

\tightbottomrule
\end{tabularx}

\caption{
Cross-criterion evaluation of policies trained with contact
audio and MuJoCo physics rewards.
}
\label{tab:cross_criterion}
\end{table}

\begin{figure}[!t]
\centering
\includegraphics[width=\columnwidth]
{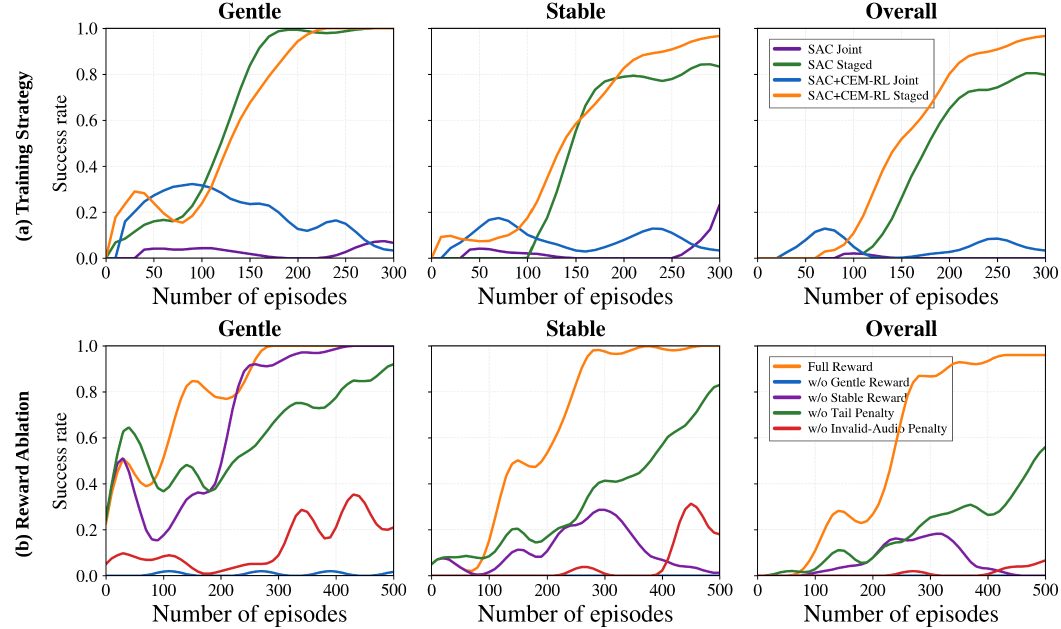}
\caption{(a) Joint versus
gentle-to-stable SAC, with and without CEM-guided exploration.
(b) Ablation of individual contact-audio reward components.}
\label{fig:policy_reward_ablation}
\end{figure}

\begin{table*}[!t]
\centering
\scriptsize
\setlength{\tabcolsep}{2.0pt}
\renewcommand{\arraystretch}{1.02}

\begin{tabularx}{\textwidth}{
@{}
>{\raggedright\arraybackslash}p{0.140\textwidth}
>{\raggedright\arraybackslash}p{0.050\textwidth}
>{\raggedright\arraybackslash}p{0.110\textwidth}
>{\centering\arraybackslash}p{0.12\textwidth}
*{2}{Y}
Z
@{}
}

\tighttoprule
\rowcolor{tablehead}
\textbf{Objects}
& \textbf{Pretrain}
& \textbf{Adapt. Reward}
& \textbf{Adaptation episodes}
& \textbf{Gentle success (\%)}
& \textbf{Stable success (\%)}
& \textbf{Overall success (\%)} \\
\tightmidrule

\multirow[t]{10}{*}{
    \raisebox{-4.6\baselineskip}{\objectlegend}
}
& \cellcolor{bestrow}\textbf{A}
& \cellcolor{bestrow}\textbf{A}
& \cellcolor{bestrow}\textbf{\fourvals{41}{49}{42}{49}}
& \cellcolor{bestrow}\textbf{\fourvals{93.33}{97.78}{95.56}{97.78}}
& \cellcolor{bestrow}\textbf{\fourvals{96.67}{93.33}{96.67}{94.44}}
& \cellcolor{bestrow}\textbf{\fourvals{91.11}{93.33}{93.33}{92.22}} \\

& A
& AV
& \fourvals{81}{93}{91}{143}
& \fourvals{86.67}{84.44}{78.89}{88.89}
& \fourvals{82.22}{85.56}{85.56}{90.00}
& \fourvals{81.11}{83.33}{73.33}{83.33} \\

& V
& A
& \fourvals{103}{112}{93}{117}
& \fourvals{85.56}{86.67}{80.00}{84.44}
& \fourvals{93.33}{88.89}{84.44}{85.56}
& \fourvals{82.22}{83.33}{75.56}{80.00} \\

& V
& V
& \fourvals{38}{37}{26}{55}
& \fourvals{46.67}{52.22}{66.67}{47.78}
& \fourvals{38.89}{43.33}{54.44}{35.56}
& \fourvals{32.22}{34.44}{41.11}{28.89} \\

& AV
& A
& \fourvals{52}{51}{56}{69}
& \fourvals{91.11}{91.11}{94.44}{95.56}
& \fourvals{95.56}{94.44}{93.33}{95.56}
& \fourvals{90.00}{88.89}{88.89}{94.44} \\

& \cellcolor{hiderow}AV
& \cellcolor{hiderow}A (occlusion)
& \cellcolor{hiderow}\fourvals{75}{64}{69}{95}
& \cellcolor{hiderow}\fourvals{91.11}{87.78}{87.78}{87.78}
& \cellcolor{hiderow}\fourvals{92.22}{91.11}{92.22}{90.00}
& \cellcolor{hiderow}\fourvals{88.89}{85.56}{82.22}{86.67} \\

& AV
& V
& \fourvals{49}{46}{37}{70}
& \fourvals{43.33}{42.22}{62.22}{43.33}
& \fourvals{36.67}{40.00}{48.89}{38.89}
& \fourvals{27.78}{31.11}{38.89}{30.00} \\

& \cellcolor{hiderow}AV
& \cellcolor{hiderow}V (occlusion)
& \cellcolor{hiderow}\fourvals{67}{52}{46}{76}
& \cellcolor{hiderow}\fourvals{28.89}{35.56}{32.22}{21.11}
& \cellcolor{hiderow}\fourvals{21.11}{36.67}{24.44}{13.33}
& \cellcolor{hiderow}\fourvals{15.56}{25.56}{21.11}{6.67} \\

& AV
& AV
& \fourvals{69}{67}{86}{74}
& \fourvals{88.89}{87.78}{91.11}{92.22}
& \fourvals{96.67}{91.11}{85.56}{88.89}
& \fourvals{86.67}{84.44}{81.11}{84.44} \\

& \cellcolor{hiderow}AV
& \cellcolor{hiderow}AV (occlusion)
& \cellcolor{hiderow}\fourvals{241}{235}{165}{274}
& \cellcolor{hiderow}\fourvals{77.78}{75.56}{67.78}{76.67}
& \cellcolor{hiderow}\fourvals{72.22}{66.67}{74.44}{71.11}
& \cellcolor{hiderow}\fourvals{64.44}{57.78}{63.33}{61.11} \\

\tightbottomrule
\end{tabularx}
\caption{Real-world reward-transfer results. Slash-separated values
follow the order bowl/dish/mug/wineglass. Audio (A), Visual
(V), and Audio-Visual (AV) denote the reward sources used for simulation pretraining and real-world adaptation.}
\label{tab:real_transfer}
\end{table*}

\subsection{Contact Audio Reward and G2S Policy Learning}
\noindent\textbf{Cross-Criterion Validation.}
To verify that $R_{\mathrm{audio}}$ reflects physical placement quality, we cross-evaluate policies trained with audio and MuJoCo physics rewards under both criteria. As shown in Table~\ref{tab:cross_criterion}, the
audio-trained policy achieves 98.33/96.67/95.00\%
gentle/stable/overall success under the independent physics criterion,
while the physics-trained policy obtains 100.00/98.33/98.33\% under the
audio criterion. 
This cross-criterion consistency indicates that the contact audio reward captures physically meaningful impact and settling behavior, supporting its use as a shared reward interface across simulation and the real world.

\noindent\textbf{Gentle-to-Stable Curriculum.}
To assess staged action-space expansion,
Figure~\ref{fig:policy_reward_ablation}(a) compares joint and
gentle-to-stable SAC with or without CEM-guided exploration under the
same contact audio reward. Joint full-action optimization performs
poorly because release and orientation variables are explored
simultaneously. Staged SAC substantially improves all success rates, and
its combination with CEM achieves the highest stable and overall
performance. In contrast, adding CEM to joint SAC remains ineffective,
showing that broader exploration cannot replace the gentle-to-stable
curriculum.

\noindent\textbf{Contact Audio Reward Ablation.}
Figure~\ref{fig:policy_reward_ablation}(b) ablates each reward term. Removing $R_{\mathrm{gentle}}$ nearly eliminates impact reduction, while removing $R_{\mathrm{stable}}$ preserves gentleness but collapses stable and overall success. Excluding $P_{\mathrm{tail}}$ permits prolonged post-contact activity with only partial stability, whereas removing $P_{\mathrm{inv}}$ allows invalid audio to yield misleading rewards. Overall, the full reward performs best by jointly constraining impact, repeated contacts, residual activity, and audio validity.

\begin{figure}[!t]
\centering
\includegraphics[width=\columnwidth]
{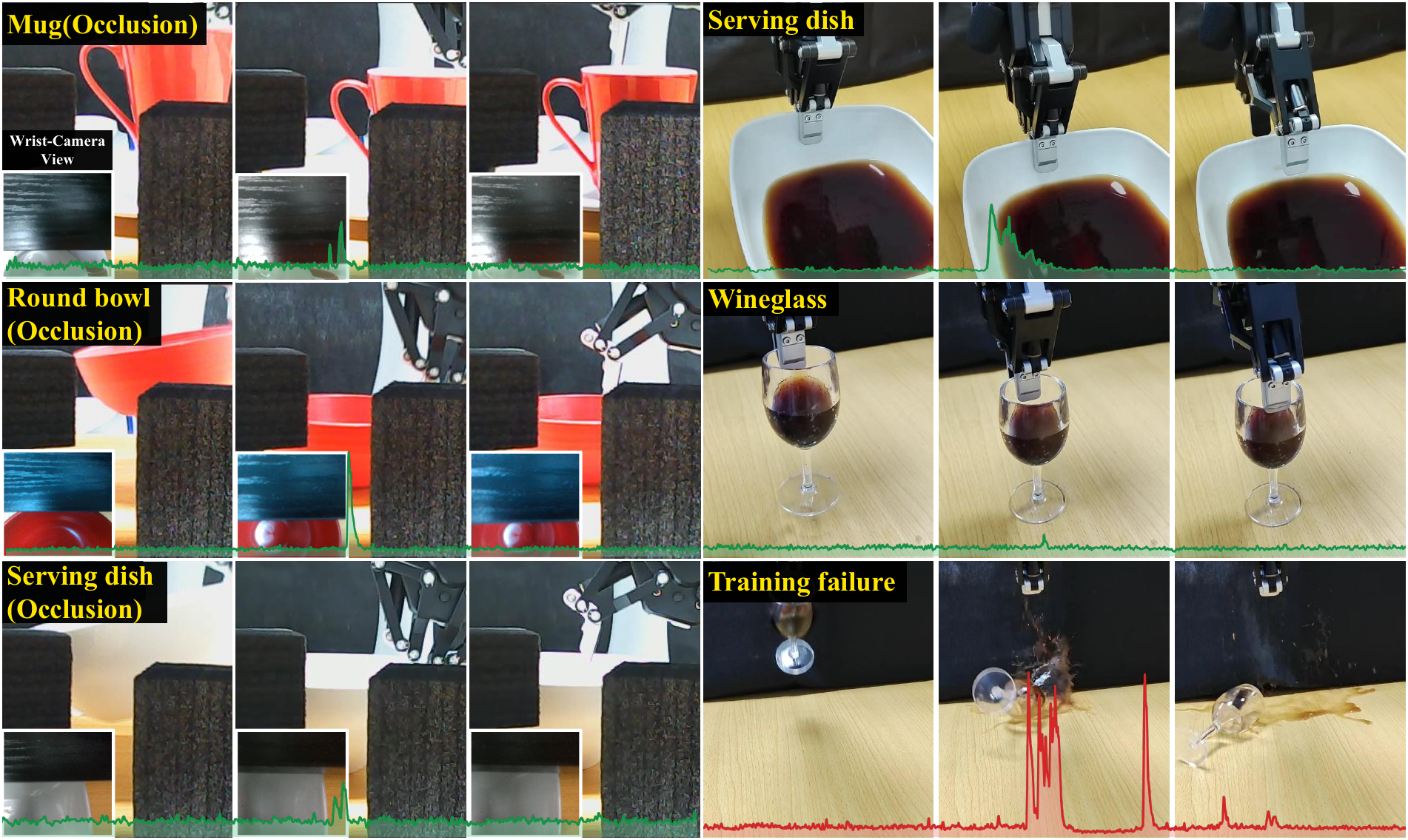}
\caption{Left: real-world placements under visual occlusion, with wrist-camera
views. Right: successful placements of two liquid-filled containers and one failure case.}
\label{fig:wineglass_sequences}
\end{figure}

\subsection{Real-World Adaptation}
\noindent\textbf{Cross-Domain Reward Transfer.}
To test whether generated simulation audio and real microphone
recordings provide a transferable reward interface, Audio (A), Visual
(V), and Audio-Visual (AV) rewards are compared during simulation
pretraining and real-world adaptation. The V reward combines bottom-to-table distance, linear and angular velocities, tilt, and slip (weights $0.25/0.25/0.20/0.20/0.10$), computed from MuJoCo physical states during simulation pretraining (as in Table~\ref{tab:cross_criterion}) and vision-estimated states on the real robot. The AV reward averages A and V. A, V, and AV denote reward sources rather than policy observations, and all configurations share the same policy, adaptation protocol, and success criteria.
As shown in Table~\ref{tab:real_transfer}, A$\rightarrow$A and
AV$\rightarrow$A achieve overall success rates of
$91.11$--$93.33\%$ and $88.89$--$94.44\%$, respectively, substantially
outperforming V$\rightarrow$V and AV$\rightarrow$V. A$\rightarrow$A also generally requires fewer adaptation episodes. 
These results demonstrate that ReCAudio-generated waveforms and real
recordings support consistent optimization during real-world adaptation
through the same $R_{\mathrm{audio}}$, validating contact audio as a
shared reward interface across simulation and reality. Compared with
visual rewards, it provides more direct supervision for transient impact and post-contact settling.

\noindent\textbf{Audio vs. Visual Supervision under Occlusion.}
To compare audio and visual supervision under incomplete contact
observations, the gray rows in Table~\ref{tab:real_transfer} evaluate
AV-pretrained policies using audio, visual, and audio-visual adaptation
rewards under occlusion. Black foam blocks and a tabletop rack obscure
the object in both external and wrist-camera views, as visualized in the
left panels of Figure~\ref{fig:wineglass_sequences}.
AV$\rightarrow$A retains 82.22--88.89\% overall success, outperforming
AV$\rightarrow$V at 6.67--25.56\% and AV$\rightarrow$AV at
57.78--64.44\%. These results show that, when visual estimation is
degraded, contact audio provides more reliable supervision for transient
impact, secondary contacts, and post-contact settling.

\noindent\textbf{Qualitative Analysis.}
Unlike the empty containers, two containers in the right panels of
Figure~\ref{fig:wineglass_sequences} are partially filled with liquid,
altering mass distribution, inertia, and post-contact motion. Successful
trials exhibit a weak impact response, a single valid contact event, and
decaying tail energy, whereas the failure produces repeated strong
responses from collision, rebound, and toppling. These results indicate that the contact audio reward remains informative under altered payload dynamics, providing qualitative evidence of
Sound2Place's robustness without explicitly modeling the liquid state.

\section{Conclusion}
We presented Sound2Place, which establishes contact audio as a shared
reward interface for gentle and stable placement across simulation and
the real world. It combines an episode-level contact audio reward,
ReCAudio-based simulated supervision, gentle-to-stable policy learning,
and bounded residual adaptation under a unified reward formulation.
Simulation and real-robot experiments demonstrate improved
reward-relevant audio fidelity, placement quality, and robustness to
visual occlusion. More broadly, this work extends interaction audio from
a policy observation to a task-level supervision signal for learning
transient contact behaviors under incomplete visual evidence and
sim-to-real mismatch. Sound2Place is evaluated mainly on sample-level generalization within
observed conditions. Generalization to unseen objects and broader
contact regimes remains future work.

\section*{Acknowledgments}
This work was supported by the National Natural Science Foundation of China (62403345) and the Shanxi Provincial Department of Science and Technology Basic Research Project (202403021212174).

\bibliography{references}

\end{document}